\documentclass[11pt]{article}

\usepackage[preprint]{acl}

\usepackage[T1]{fontenc}
\usepackage[utf8]{inputenc}
\usepackage{times}
\usepackage{latexsym}
\usepackage{microtype}
\usepackage{inconsolata}
\usepackage{amsmath}
\usepackage{amssymb}
\usepackage{mathtools}
\usepackage{enumitem}
\usepackage{hyperref}
\usepackage[capitalize]{cleveref}
\usepackage{csquotes}
\usepackage{graphicx}
\usepackage{booktabs}
\usepackage{multirow}
\usepackage{makecell}
\usepackage{tabularx}
\usepackage{xcolor}
\usepackage{xspace}
\usepackage{tikz}
\usetikzlibrary{positioning, arrows.meta, fit, backgrounds, calc, shapes.geometric}
\usepackage{pgfplots}
\usepgfplotslibrary{groupplots}
\pgfplotsset{compat=1.18}

\newcommand{\TARKIB}{\texttt{TARKIB}\xspace}

\title{When Does Joint Training Help Arabic Sarcasm, Sentiment, and Stance Detection?}

\author{Ali Abusaleh, Alexander Mehler \\
Text Technology Lab (TTLab), \\
Goethe University Frankfurt \\
\{a.abusaleh,mehler\}@em.uni-frankfurt.de}

\begin{document}
\maketitle

\begin{abstract}
Arabic sarcasm, sentiment, and stance detection draw on the same dialects and data sources and have strongly correlated labels, making them natural candidates for joint training.
We compare joint training with single-task controls with the same recipe on a frozen MAR\-BERT\-v2 with task-specific LoRA adapters.
We cross two factors: how much trainable capacity the tasks share, from isolated adapters to a fully shared encoder, and how much stance training data is available, from 100\% down to 5\%.
The test bed beats published baselines on 4 of 7 benchmarks.
With full data, no level of sharing helps.
With isolated task adapters, joint training hurts at 5\% of stance data, on test and development data.
With shared capacity and scarce stance data, it gains 1--2 points on test, which development data confirm in only one setting.
The full-data result and the gains largely survive per-task checkpoint selection, a matched training budget, and repeated runs.
Neither encoder strength nor label co-occurrence explains why so little transfers; probing shows that single- and multi-task models adapt the same upper layers in much the same way.
Joint training of these tasks is thus worth trying only for a data-poor task, and only with shared capacity.\footnotemark
\end{abstract}
\footnotetext{Code, splits, and predictions will be released upon acceptance.}

\section{Introduction}
\label{sec:intro}

Online Arabic text often combines Modern Standard Arabic (MSA) with regional dialects \cite{Hamed:et:al:2025}, and an utterance perceived as sincere by speakers of one dialect may be read as sarcastic by speakers of another.
Sarcasm detection, sentiment analysis, and stance detection all depend on reading such cues, and their labels are related.
Sentiment and stance are correlated in English tweets \cite{mohammad2017stance}, and on Arabic tweets annotated for several tasks, sentiment alone predicts stance well above chance and sarcasm concentrates in negative sentiment (\autoref{sec:data}).
Some datasets even annotate several of these tasks on the same tweets \cite{farha2021wanlp,alturayeif2022mawqif}.
Yet Arabic systems typically fine-tune a separate encoder for each task--dataset pair \cite{anlprg2024stanceeval}, and multi-task modelling of these tasks remains rare \cite{mahdaouy2021deepmultitaskmodelsarcasm}.

Should they be trained together?
Work on English shows that multi-task learning on a pretrained encoder often brings little or negative transfer \cite{pruksachatkun-etal-2020-intermediate,aghajanyan-etal-2021-muppet,weller-etal-2022-use}.
This work rarely asks when transfer appears or why it is small, and it has not been tested for Arabic, where dialectal variation might make shared supervision more valuable.
A null result is also only as convincing as the design's ability to show a gain: if the tasks share almost no trainable parameters, or every task has ample data, joint training has little room to help.

We therefore turn both conditions into experimental axes.
On a test bed that adapts a frozen Arabic encoder \cite{abdul-mageed-etal-2021-arbert} with task-specific LoRA adapters \cite{hu2022lora}, we vary how much trainable capacity the tasks share, from nothing to the whole encoder, and cross it with the amount of stance training data, from all of it to 5\%.
Every multi-task (MT) model is compared with single-task (ST) models of the same architecture and recipe, over five seeds, with configurations chosen on development data and bootstrap intervals over seeds and examples.
The test bed is strong enough for the question: it beats published baselines on 4 of 7 comparable benchmark rows.

The answer depends on both axes together (\autoref{fig:scarcity}).
With full data, no level of sharing helps (\autoref{sec:full}).
With isolated task adapters, joint training hurts at the scarcest setting: with 5\% of stance data, MT trails ST by 1.1 points on test and 1.3 on development data (\autoref{sec:scarce}).
When the tasks share an adapter, MT is ahead on stance by 1.9 points at 25\% and 1.1 at 10\%.
This gain fades at 5\%, and development data confirm it only with a truncated encoder, so we treat it as a regime in which joint training may help, not as an established effect.
The full-data result and the gains largely survive per-task checkpoint selection, a training budget matched to the three single-task runs, and repeating every run (\autoref{sec:controls}); the loss at 5\% rests on one run per seed.

We then ask why so little transfers (\autoref{sec:why}).
A weaker encoder opens no gap with full data, and training co-annotated tweets with all their labels at once hurts, so neither encoder strength nor label co-occurrence explains the result.
The evidence instead points to redundancy: a task's own adapter already encodes part of its partners' signal, and single- and multi-task models adapt the same upper layers in much the same way, on top of lower layers that encode word roots in every condition.

Our contributions are:
\begin{itemize}[nosep,leftmargin=*]
\item A controlled study of joint training for three related Arabic tasks that crosses shared capacity with target-task data, with matched single-task controls, five seeds, bootstrap intervals, and controls for checkpoint selection, training budget, and run-to-run variation (\autoref{sec:results}).
\item Tests of three explanations for the small transfer: encoder strength and label co-occurrence are ruled out, and probing supports the third, label redundancy (\autoref{sec:why}).
\item Layer-wise evidence that single- and multi-task adaptation change the same upper layers and leave the root-bearing lower layers intact (\autoref{sec:why}), and practical guidance on when to share (\autoref{sec:conclusion}).
\end{itemize}

\section{Related Work}
\label{sec:related}

\paragraph{Arabic sarcasm, sentiment, and stance.}
The WANLP 2021 shared task released ArSarcasm-v2 for joint sarcasm and sentiment detection \cite{farha2021wanlp}, building on ArSarcasm \cite{abufarha2020arsarcasm}, and iSarcasmEval added author-intended sarcasm labels \cite{farha2022isarcasmeval}.
Mawqif annotates stance, sentiment, and sarcasm on the same tweets \cite{alturayeif2022mawqif}.
Sentiment resources include Mazajak \cite{farha2019mazajak}, ArSAS \cite{elmadany2018arsas}, and Arabic 100k Reviews \cite{kaggleArabic100k,elbasiony2024xai}; stance resources include ArabicStanceX \cite{alkhathlan2025arabicstancex} and ExaASC \cite{jaziriyan2021exaasc}.
Most systems fine-tune one AraBERT \cite{antoun-etal-2020-arabert} or MARBERT \cite{abdul-mageed-etal-2021-arbert} model per task--dataset pair; even StanceEval2024 systems that address all three tasks train a separate model per task \cite{anlprg2024stanceeval}.
\citet{mahdaouy2021deepmultitaskmodelsarcasm} combine a shared BERT encoder with an attention interaction module for Arabic sarcasm and sentiment, and SAIDS \cite{kaseb-farouk-2022-saids} feeds predicted sarcasm and dialect into a sentiment classifier on ArSarcasm-v2.
For dialectal sentiment, SARF \cite{abusaleh-etal-2026-ttlab} fuses surface, stemmed, and root views on a shared MAR\-BERT\-v2 encoder; single morphological views degrade performance, whereas their joint integration helps.

\paragraph{When does multi-task learning help?}
Task affinity varies widely and is hard to predict, so which tasks to group must be measured \cite{standley2020tasks,fifty2021groupings}.
On pretrained encoders, intermediate-task and multi-task training help only for some target tasks \cite{pruksachatkun-etal-2020-intermediate}, multi-task pre-finetuning pays off only at scale \cite{aghajanyan-etal-2021-muppet}, and the choice between multi-task and sequential training depends on dataset sizes \cite{weller-etal-2022-use}.
Adapters keep task knowledge in separate modules and combine it afterwards \cite{pmlr-v97-houlsby19a,pfeiffer-etal-2021-adapterfusion}; explicit sharing mechanisms include sluice networks \cite{ruder2019latent} and graph attention over tasks \cite{velickovic2018gat_iclr}.
We vary shared capacity and target-task data together, and test the explanations these studies leave open.

\paragraph{Sentiment as a cue for stance, and probing.}

\citet{mohammad2017stance} show that sentiment and stance are correlated but not interchangeable in English tweets, and for Arabic, supplying a sentiment label predicted by an external model in a cloze-style prompt improves stance detection \cite{verma-etal-2026-ttlab}.
That gain comes from an extra \emph{input} that carries information from additional data, not from the parameter sharing we test.

Probing studies show that pretrained encoders organise linguistic information by depth \cite{tenney-etal-2019-bert}, that fine-tuning mainly changes the upper layers \cite{merchant-etal-2020-happens,mosbach-etal-2020-interplay-fine}, and that Arabic transformers hold morphological knowledge mainly in lower and middle layers \cite{abdelali2022posthoc}.
We compare how single- and multi-task adaptation change these layers.

\section{Study Design}
\label{sec:design}

\subsection{Tasks and data}
\label{sec:data}

We use seven datasets spanning the three tasks (\autoref{tab:datasets}).
We keep official test splits where available (e.g., Mawqif's 619-tweet test set) and otherwise construct deterministic, dataset-specific holdout splits; development splits are fixed before training.
Because ArSarcasm was built by re-annotating existing sentiment corpora \cite{abufarha2020arsarcasm}, we hashed the normalised text of every split of every source: no tweet is shared between ArSAS and ArSarcasm-v2, and cross-source overlap is limited to 77 iSarcasmEval and 63 ArSarcasm-v2 development tweets that also occur in the other dataset's training split, plus a single test tweet.

Gold dialect labels exist for ArSarcasm-v2 and iSarcasmEval; for the other datasets we predict them per instance with a public MAR\-BERT\-v2 dialect classifier \cite{ibrahimamin_marbertv2_arabic_written_dialect_classifier}.
Preprocessing is light (Unicode NFC normalisation, tatweel removal, placeholders for URLs and user mentions, hashtags without \#, character repetitions capped at two, truncation to 128 subword tokens); we keep diacritics and alef, ya, and hamza variants, because they carry dialect and register signal.

The tasks are related: on Mawqif, 97\% of positive tweets are labelled \emph{favor} and 75\% of negative tweets \emph{against}, and sentiment alone predicts stance with 76\% accuracy against a 61\% majority baseline (Cram\'{e}r's $V{=}0.53$); on ArSarcasm-v2, 42\% of negative tweets are sarcastic against 2\% of positive ones ($V{=}0.48$).

\begin{table*}[t]
\centering
\small
\setlength{\tabcolsep}{4pt}
\caption{Datasets and splits used in the experiments. Counts are source rows; multi-task loaders expand a row into one example per task. Splits are the local processed train/dev/test files. Superscripts: $g$ = gold dialect labels, $p$ = MARBERTv2-predicted dialects, and $s$ = evaluated on the two-way positive/negative subset.}
\label{tab:datasets}
\begin{tabular}{@{}l p{2.3cm} c p{2.5cm} c l@{}}
\toprule
Dataset & Task & Train/Dev/Test & Dialects & Classes & Source \\
\midrule
Mawqif              & Sarcasm, Sentiment, Stance & 2801/350/619   & all\textsuperscript{\,p}                     & 2/3/3 & \cite{alturayeif2022mawqif} \\
ArSarcasm-v2        & Sarcasm, Sentiment         & 11294/1254/3000 & MSA, EGY, LEV, GLF, MAG\textsuperscript{\,g} & 2/3   & \cite{farha2021wanlp} \\
iSarcasmEval        & Sarcasm                    & 2792/310/1400  & MSA, EGY, LEV, GLF, MAG\textsuperscript{\,g} & 2     & \cite{farha2022isarcasmeval} \\
ArSAS               & Sentiment                  & 15917/1989/1991  & all\textsuperscript{\,p}                     & 3     & \cite{elmadany2018arsas} \\
Arabic 100k Reviews & Sentiment                  & 79999/9999/10001 & all\textsuperscript{\,p}                     & 3\textsuperscript{\,s} & \cite{kaggleArabic100k} \\
ArabicStanceX       & Stance                     & 10359/1141/2977  & Gulf-dominant\textsuperscript{\,p}           & 3     & \cite{alkhathlan2025arabicstancex} \\
ExaASC              & Stance                     & 6144/682/2743  & Gulf-dominant\textsuperscript{\,p}           & 3     & \cite{jaziriyan2021exaasc} \\
\bottomrule
\end{tabular}
\end{table*}

\subsection{Test bed}
\label{sec:testbed}

The test bed, \TARKIB, adapts a frozen MAR\-BERT\-v2 encoder with LoRA adapters ($r{=}8$, on $Q$ and $V$) for each task; batches are single-task, so only the active task's adapters receive gradients.
The token states are mean-pooled and pass through two small modules shared by all tasks, an MSA pivot (one transformer layer over four learned anchor vectors) and a gated fusion of 32 surface morphological features, before three task-specific MLP heads; tasks are weighted by learned uncertainty \cite{kendall2018cvpr} and sampled in proportion to $n_t^{0.5}$.
The model trains 12.7M of its 176M parameters (\autoref{app:testbed}).

We train with AdamW (learning rate $2\times10^{-4}$, batch size 128) for 20k steps and select checkpoints on mean development macro-F1.

All design decisions were made on development data (\autoref{app:ablations}); two early choices made on test data, the warm-up ratio and the backbone, were re-checked on development data (\autoref{app:backbone}).
AraBERT-large-twitter, twice the size, is 0.7 points ahead on development data (three seeds); we keep MARBERTv2 because every comparison is made within one encoder and the larger one doubles the cost of each of the study's runs.

The test bed's three-seed test macro-F1 is 0.728 on sarcasm, 0.730 on sentiment, and 0.723 on stance, and it beats published baselines on 4 of 7 comparable benchmark rows, by 5.4--8.7 points (\autoref{app:benchmarks}).

These wins are not due to joint training: the single-task control also beats all four baselines.
A prompted LLM, Gemma~4 (8B), reaches 0.531 zero-shot and 0.627 with three examples per class, about 10 points behind (\autoref{app:llm}).

\subsection{The two axes}
\label{sec:axes}

\paragraph{Shared capacity.}
We compare MT and ST at four levels of sharing, which differ in what the tasks share in MT training: \emph{isolated} (task adapters only, with the pivot and the fusion removed, so nothing trainable is shared), \emph{pooled} (the test bed as described, sharing the two modules on the pooled representation), \emph{shared adapter} (one rank-24 LoRA adapter for all tasks, with as many parameters as three rank-8 adapters), and \emph{shared encoder} (all encoder weights trainable, learning rate $2\times10^{-5}$).
At each level, the ST control has the same architecture and recipe but is trained on one task's sources.
Only the shared adapter and the shared encoder let one task's gradients reach another task's token states; below, \emph{shared capacity} refers to these two levels.

\paragraph{Target-task data.}
We keep a fixed random 25\%, 10\%, or 5\% of every stance source's training data, the same subset for all seeds and for both MT and ST, while sarcasm and sentiment keep all their data.
Stance is the natural target: it has the strongest label association with sentiment, and on Mawqif its tweets carry all three labels.
The shared encoder is run at 100\% and 10\% only.

\paragraph{Statistics.}
Every cell has five seeds (42--46), except the pooled level at 25\%, which has four.
For each of 1{,}000 bootstrap resamples, we draw seeds with replacement (the same seeds for MT and ST) and test or development examples with replacement (the same examples for every model), and recompute macro-F1.
We report MT$-$ST in points with its 95\% interval.

Repeating a run with the same configuration and seed changes its result by up to about 0.6 points, through nondeterministic GPU kernels and different GPU types; we therefore ran every MT cell at 100\% and 10\% of stance data, and the shared adapter at 25\%, twice per seed, pool both runs, and add a level to the bootstrap: seeds, then runs within each drawn seed, then examples.
MT checkpoints are selected on mean development macro-F1 and each ST checkpoint on its own task alone, which makes ST development scores somewhat optimistic; we therefore read test and development data together, and check in \autoref{sec:controls} that selecting each MT task on its own score does not change the conclusions.

\subsection{Testing the explanations}
\label{sec:explanations-setup}

\paragraph{Encoder strength.}
We keep only the encoder's first 6 or 3 transformer layers, with full data at the pooled and shared-encoder levels, and with 10\% of stance data at the pooled and shared-adapter levels.

\paragraph{Label co-occurrence.}
Every training tweet that is labelled for more than one task (14{,}033 tweets from Mawqif and ArSarcasm-v2) contributes the losses of all its tasks in the same step, instead of appearing as separate single-task examples.

\paragraph{Representations.}
We probe for triliteral roots, the unit around which Arabic lexical meaning is organised: we annotate word occurrences with their root using CAMeL Tools \cite{obeid-etal-2020-camel}, keep 400 roots with at least three lemmas, and at every layer fit a nearest-centroid probe on some lemmas of each root and evaluate it on \emph{held-out} lemmas, against chance, shuffled roots \cite{hewitt-liang-2019-designing}, a character-trigram baseline, and two subword baselines (only 13\% of held-out lemmas share any subword piece with the training lemmas of their root).
We compare MT and ST representations with linear CKA \cite{kornblith2019cka}, decode one task's labels from another task's adapter with logistic-regression probes, switch off one layer's adapter at a time, and measure with principal angles how much of each isolated adapter's subspace a shared adapter covers.

\section{Does Joint Training Help?}
\label{sec:results}

\begin{table*}[t]
\centering
\footnotesize
\setlength{\tabcolsep}{4pt}
\caption{Multi-task minus single-task macro-F1 (points) by level of sharing and amount of stance training data; five seeds, 95\% bootstrap interval in brackets; bold: interval excludes zero.
100\%: mean over the three tasks; 25--5\%: stance, the only task whose data is reduced. $^{*}$Two MT runs per seed (ten runs), hierarchical bootstrap over seeds, runs within seeds, and examples; other cells: one run per seed, bootstrap over seeds and examples. 
$^{\dagger}$Four seeds. The shared encoder is run at 100\% and 10\% only.}
\label{tab:sharing}
\begin{tabular}{llcccc}
\toprule
& & \multicolumn{4}{c}{Stance training data} \\
\cmidrule(lr){3-6}
Sharing & & 100\% & 25\% & 10\% & 5\% \\
\midrule
\multirow{2}{*}{Isolated} & Test & +0.14 {\tiny[$-$0.41, +0.68]}$^{*}$ & $-$0.51 {\tiny[$-$1.67, +0.54]} & $-$0.00 {\tiny[$-$0.81, +0.72]}$^{*}$ & \textbf{$-$1.11 {\tiny[$-$1.83, $-$0.41]}} \\
 & Dev & \textbf{$-$0.98 {\tiny[$-$1.55, $-$0.45]}}$^{*}$ & $-$0.48 {\tiny[$-$1.63, +0.53]} & $-$0.28 {\tiny[$-$1.48, +0.87]}$^{*}$ & \textbf{$-$1.26 {\tiny[$-$2.59, $-$0.08]}} \\
\midrule
\multirow{2}{*}{Pooled} & Test & +0.22 {\tiny[$-$0.40, +0.73]}$^{*}$ & +0.23 {\tiny[$-$0.77, +1.16]}$^{\dagger}$ & +0.35 {\tiny[$-$0.72, +1.49]}$^{*}$ & +0.13 {\tiny[$-$0.99, +1.44]} \\
 & Dev & $-$0.55 {\tiny[$-$1.05, +0.01]}$^{*}$ & $-$0.12 {\tiny[$-$1.29, +1.15]}$^{\dagger}$ & $-$0.11 {\tiny[$-$1.37, +1.23]}$^{*}$ & $-$0.69 {\tiny[$-$2.15, +0.71]} \\
\midrule
\multirow{2}{*}{Shared adapter} & Test & $-$0.09 {\tiny[$-$0.64, +0.47]}$^{*}$ & \textbf{+1.90 {\tiny[+1.06, +2.65]}}$^{*}$ & \textbf{+1.13 {\tiny[+0.21, +1.94]}}$^{*}$ & +0.67 {\tiny[$-$0.36, +1.62]} \\
 & Dev & $-$0.35 {\tiny[$-$1.03, +0.31]}$^{*}$ & $-$0.04 {\tiny[$-$1.44, +1.32]}$^{*}$ & +0.05 {\tiny[$-$1.50, +1.51]}$^{*}$ & $-$0.26 {\tiny[$-$1.73, +1.24]} \\
\midrule
\multirow{2}{*}{Shared encoder} & Test & $-$0.23 {\tiny[$-$0.68, +0.23]}$^{*}$ & -- & \textbf{+0.98 {\tiny[+0.01, +1.86]}}$^{*}$ & -- \\
 & Dev & $-$0.39 {\tiny[$-$0.95, +0.21]}$^{*}$ & -- & $-$0.61 {\tiny[$-$1.97, +0.77]}$^{*}$ & -- \\
\bottomrule
\end{tabular}
\end{table*}

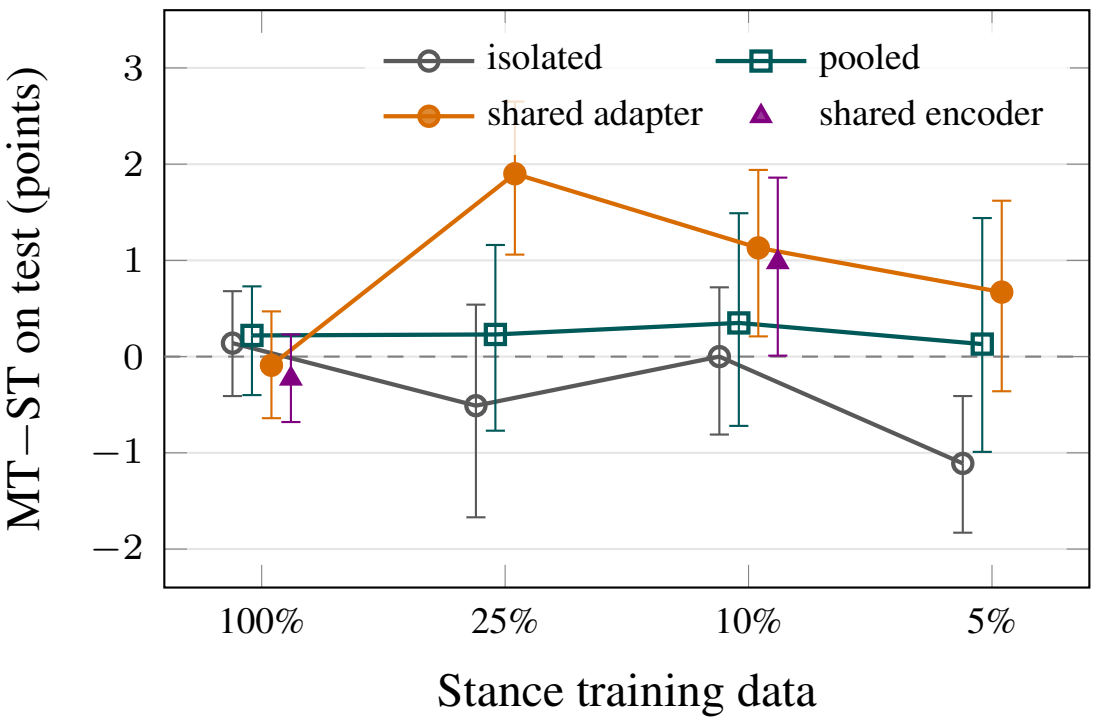
\begin{figure}[t]
\centering
\begin{tikzpicture}
\begin{axis}[
  width=\columnwidth, height=5.4cm,
  xmin=0.6, xmax=4.4, xtick={1,2,3,4}, xticklabels={100\%,25\%,10\%,5\%},
  xlabel={Stance training data}, ylabel={MT$-$ST on test (points)},
  ymin=-2.4, ymax=3.6, ytick={-2,-1,0,1,2,3},
  ymajorgrids, grid style={gray!20},
  tick label style={font=\scriptsize}, label style={font=\footnotesize},
  legend style={font=\scriptsize, at={(0.98,0.98)}, anchor=north east, draw=none, fill=white, fill opacity=0.8, text opacity=1},
  legend columns=2, legend cell align=left,
  error bars/y dir=both, error bars/y explicit,
  every axis plot/.append style={thick, mark size=1.8pt},
]
\addplot[gray, dashed, thin, forget plot, error bars/draw error bar/.code={}] coordinates {(0.6,0) (4.4,0)};
\addplot[color=gray!70!black, mark=o] coordinates {
  (0.88,0.14) += (0,0.54) -= (0,0.55)
  (1.88,-0.51) += (0,1.05) -= (0,1.16)
  (2.88,0.00) += (0,0.72) -= (0,0.81)
  (3.88,-1.11) += (0,0.70) -= (0,0.72)};
\addlegendentry{isolated}
\addplot[color=teal!70!black, mark=square] coordinates {
  (0.96,0.22) += (0,0.51) -= (0,0.62)
  (1.96,0.23) += (0,0.93) -= (0,1.00)
  (2.96,0.35) += (0,1.14) -= (0,1.07)
  (3.96,0.13) += (0,1.31) -= (0,1.12)};
\addlegendentry{pooled}
\addplot[color=orange!85!black, mark=*] coordinates {
  (1.04,-0.09) += (0,0.56) -= (0,0.55)
  (2.04,1.90) += (0,0.75) -= (0,0.84)
  (3.04,1.13) += (0,0.81) -= (0,0.92)
  (4.04,0.67) += (0,0.95) -= (0,1.03)};
\addlegendentry{shared adapter}
\addplot[color=violet, mark=triangle*, only marks] coordinates {
  (1.12,-0.23) += (0,0.46) -= (0,0.45)
  (3.12,0.98) += (0,0.88) -= (0,0.97)};
\addlegendentry{shared encoder}
\end{axis}
\end{tikzpicture}
\caption{MT$-$ST on test by level of sharing and amount of stance training data (five seeds, two MT runs per seed at 100\% and 10\% and for the shared adapter at 25\%; bars: 95\% bootstrap interval; 100\%: mean over tasks, otherwise stance). Gains appear only with shared capacity and scarce data and fade at 5\%; with isolated adapters, joint training hurts at 5\%. Development results are in \autoref{tab:sharing}.}
\label{fig:scarcity}
\end{figure}

\autoref{tab:sharing} and \autoref{fig:scarcity} give the full grid.

\subsection{Full data: no gain at any level of sharing}
\label{sec:full}

With all training data, no level of sharing gives a reliable gain: every test interval contains zero, and on development data ST is ahead at every level, significantly so with isolated adapters ($-0.98$ points; \autoref{tab:sharing}).
The same holds for every trainable module we tried sharing on the way to the test bed: a linear sluice mixer, a graph-attention mixer, a capacity-matched shared adapter, and a BiLSTM over the adapted token states each lower the test mean (by 0.3--0.6 points), and none improves the development mean (\autoref{app:ablations}).
A shorter schedule does not change this either: the ST stance model reaches its best development score after only 2.5--3k of its 20k steps in two of three seeds, but with both models trained for 5k steps, MT trails ST by 0.87 points on test ($[-1.34, -0.40]$) and 0.95 on development data ($[-1.65, -0.30]$).
%
No reliable gains are observed across dialects: for the pooled model, all 15 MT$-$ST differences per dialect and task have confidence intervals that include zero (\autoref{app:dialects}).
The one consistent per-source gain is on Mawqif sentiment with a shared encoder ($+2.3\pm1.1$ points over five seeds), whose tweets are also annotated for stance and sarcasm; \autoref{sec:why} tests whether such co-annotation drives transfer.

\subsection{Scarce data: gains need shared capacity}
\label{sec:scarce}

With less stance data, joint training helps only where the tasks share trainable capacity, and with isolated adapters it eventually hurts.
With a shared adapter, MT is ahead on test by 1.90 points at 25\% of stance data ($[+1.06, +2.65]$; MT 0.703 vs.\ ST 0.684) and by 1.13 at 10\% ($[+0.21, +1.94]$), and a shared encoder is ahead by 0.98 at 10\%, an interval that only just excludes zero ($[+0.01, +1.86]$).
The difference comes from the MT side: at 10\%, ST stance reaches 0.659--0.665 at every level, while MT reaches 0.663--0.665 without shared capacity and 0.671--0.674 with it.

The gain does not grow as stance data shrink further: at 5\%, the shared adapter is 0.67 points ahead and its interval includes zero.
With isolated adapters, scarcity makes joint training harmful: at 5\%, MT is 1.11 points behind ST on test and 1.26 on development data, the only scarce cell in which both intervals exclude zero.

The pooled modules sit in between and stay within 0.35 points of ST on test at every amount of data.
Development data do not confirm the gains: their intervals are wide (about $\pm1.5$ points) and centred near zero ($-0.04$, $+0.05$, and $-0.61$).
We therefore read shared capacity under scarcity as the one regime in which joint training may help, and the loss with isolated adapters at 5\% as the firmer result, because it appears on both test and development data.

\begin{table}[t]
\centering
\footnotesize
\setlength{\tabcolsep}{2.5pt}
\caption{Protocol controls (MT$-$ST in points, five seeds, one MT run per seed, 95\% bootstrap interval; bold: excludes zero). 100\%: mean over tasks; 25\% and 10\%: stance.
(a) Each MT task takes the checkpoint best on its own development score, as the ST controls do. (b) MT trained for 60k steps, the summed budget of the three 20k-step ST runs; checkpoint selected on mean development macro-F1.}
\label{tab:controls}
\resizebox{\columnwidth}{!}{%
\begin{tabular}{llcc}
\toprule
Stance data & Sharing & $\Delta$ test & $\Delta$ dev \\
\midrule
\multicolumn{4}{l}{\textit{(a) Per-task checkpoint selection}} \\
100\% & isolated & +0.47 {\tiny[$-$0.04, +1.07]} & \textbf{$-$0.67 {\tiny[$-$1.39, $-$0.02]}} \\
100\% & pooled & +0.37 {\tiny[$-$0.13, +0.90]} & $-$0.16 {\tiny[$-$0.73, +0.42]} \\
100\% & shared adapter & +0.08 {\tiny[$-$0.46, +0.65]} & +0.02 {\tiny[$-$0.62, +0.69]} \\
100\% & shared enc. & +0.32 {\tiny[$-$0.27, +1.04]} & +0.19 {\tiny[$-$0.37, +0.83]} \\
25\% & shared adapter & \textbf{+1.92 {\tiny[+1.03, +2.84]}} & +0.12 {\tiny[$-$1.29, +1.48]} \\
10\% & isolated & +0.22 {\tiny[$-$0.43, +0.99]} & +0.02 {\tiny[$-$1.08, +1.09]} \\
10\% & pooled & +0.28 {\tiny[$-$1.13, +1.41]} & +0.40 {\tiny[$-$1.10, +1.84]} \\
10\% & shared adapter & +0.88 {\tiny[$-$0.05, +1.87]} & +0.40 {\tiny[$-$1.13, +1.96]} \\
10\% & shared enc. & \textbf{+1.52 {\tiny[+0.46, +2.59]}} & $-$0.06 {\tiny[$-$1.54, +1.37]} \\
\midrule
\multicolumn{4}{l}{\textit{(b) Matched training budget (60k MT steps)}} \\
100\% & pooled & +0.12 {\tiny[$-$0.35, +0.61]} & $-$0.32 {\tiny[$-$0.84, +0.21]} \\
100\% & shared adapter & +0.14 {\tiny[$-$0.36, +0.71]} & $-$0.53 {\tiny[$-$1.14, +0.14]} \\
10\% & shared adapter & \textbf{+1.31 {\tiny[+0.39, +2.22]}} & +0.02 {\tiny[$-$1.48, +1.47]} \\
\bottomrule
\end{tabular}}
\end{table}

\subsection{Controls}
\label{sec:controls}

Three features of the protocol could hide a gain or create one (\autoref{tab:controls}).

\paragraph{Checkpoint selection.}
The MT model keeps the one checkpoint with the best mean development score, whereas each ST model keeps the best checkpoint for its own task, so an MT task whose best step lies elsewhere is put at a disadvantage.
We stored the predictions of every evaluation step in the repeated runs and let each MT task take the step best on its own development score.
This raises MT by 0.1--0.6 points at full data, but every test interval still contains zero, and with isolated adapters ST stays ahead on development data ($-0.67$).
With scarce data, the gains largely remain: $+1.92$ for the shared adapter at 25\% and $+1.52$ for the shared encoder at 10\%, while the shared adapter at 10\% ($+0.88$) now has an interval that includes zero.

\paragraph{Training budget.}
The MT model trains three tasks in 20k steps, whereas the three ST models together train for 60k.
Giving the MT model 60k steps changes MT$-$ST at full data by at most 0.3 points, with every test interval containing zero, and the shared adapter at 10\% of stance data gains 1.31 points ($[+0.39, +2.22]$), about as much as with 20k steps.
MT therefore does not lose at full data for lack of training, nor does it gain under scarcity because of its shorter schedule.

\paragraph{Repeated runs.}
The first run of each seed alone gave larger gains, $+2.20$ for the shared adapter at 25\% and $+1.41$ and $+1.16$ for the shared adapter and encoder at 10\%; the second run gave $+1.60$, $+0.84$, and $+0.80$.
The two runs of the same five seeds thus differ by up to 0.6 points, and either run alone moves the estimate by up to 0.3 points from the pooled one.
We therefore rely on the intervals that pool both runs (\autoref{tab:sharing}); at full data, neither run of any level excludes zero on test.

\section{Why Does So Little Transfer?}
\label{sec:why}

\begin{table}[t]
\centering
\footnotesize
\setlength{\tabcolsep}{3pt}
\caption{Three explanations of why joint training adds so little, what each predicts, and what we observe.}
\label{tab:predictions}
\resizebox{\columnwidth}{!}{%
\begin{tabular}{p{2.0cm}p{2.9cm}p{3.4cm}}
\toprule
Explanation & Prediction & Observed \\
\midrule
Label redundancy & a task's adapter already encodes its partners' labels, and MT and ST adapt the encoder alike & yes: the stance adapter decodes sentiment above the frozen encoder (0.611 vs.\ 0.582); MT--ST CKA at the seed-noise ceiling up to layer 11 (\autoref{fig:redundant}b) \\
Encoder strength & MT$-$ST grows as the encoder weakens & no: within $\pm$0.5 on test at 12, 6, and 3 layers with full data; with 10\% stance, the shared-adapter gain persists but does not grow reliably (\autoref{tab:mechanisms}a) \\
Label co-occurrence & training co-annotated tweets with all their labels helps & no: lower development scores at every level (\autoref{tab:mechanisms}b) \\
\bottomrule
\end{tabular}}
\end{table}

\begin{table}[t]
\centering
\footnotesize
\setlength{\tabcolsep}{2.5pt}
\caption{Tests of two explanations (MT$-$ST in points, five seeds, 95\% bootstrap interval; bold: excludes zero). MT: test mean macro-F1 of the MT model (10\% rows: stance). (a) The encoder truncated to its first $k$ layers, with full data and with 10\% of stance data; $^{*}$12-layer rows at 10\% pool two runs per seed (\autoref{tab:sharing}). (b) Co-annotated tweets contribute all their labels in the same step, compared with the ST control of the same level.}
\label{tab:mechanisms}
\resizebox{\columnwidth}{!}{%
\begin{tabular}{llccc}
\toprule
& Sharing & MT & $\Delta$ test & $\Delta$ dev \\
\midrule
\multicolumn{5}{l}{\textit{(a) Encoder depth}} \\
\multicolumn{5}{l}{\textit{\phantom{(a) }100\% data}} \\
12 layers & pooled & .724 & +0.25 {\tiny[$-$0.34, +0.82]} & $-$0.53 {\tiny[$-$1.05, +0.04]} \\
12 layers & shared enc. & .728 & $-$0.21 {\tiny[$-$0.65, +0.26]} & $-$0.47 {\tiny[$-$1.05, +0.13]} \\
6 layers & pooled & .713 & +0.17 {\tiny[$-$0.27, +0.72]} & +0.02 {\tiny[$-$0.53, +0.56]} \\
6 layers & shared enc. & .717 & +0.05 {\tiny[$-$0.68, +0.83]} & +0.12 {\tiny[$-$0.49, +0.75]} \\
3 layers & pooled & .696 & +0.08 {\tiny[$-$0.35, +0.50]} & +0.25 {\tiny[$-$0.38, +0.88]} \\
3 layers & shared enc. & .694 & +0.43 {\tiny[$-$0.04, +0.91]} & $-$0.48 {\tiny[$-$1.11, +0.11]} \\
\multicolumn{5}{l}{\textit{\phantom{(a) }10\% stance}} \\
12 layers & pooled & .663 & +0.35 {\tiny[$-$0.72, +1.49]}$^{*}$ & $-$0.11 {\tiny[$-$1.37, +1.23]}$^{*}$ \\
12 layers & shared adapter & .671 & \textbf{+1.13 {\tiny[+0.21, +1.94]}}$^{*}$ & +0.05 {\tiny[$-$1.50, +1.51]}$^{*}$ \\
6 layers & pooled & .645 & $-$0.76 {\tiny[$-$1.73, +0.22]} & $-$0.47 {\tiny[$-$1.83, +0.74]} \\
6 layers & shared adapter & .653 & \textbf{+1.13 {\tiny[+0.10, +2.14]}} & +1.10 {\tiny[$-$0.27, +2.48]} \\
3 layers & pooled & .608 & +0.06 {\tiny[$-$1.25, +1.46]} & +0.20 {\tiny[$-$1.40, +1.86]} \\
3 layers & shared adapter & .614 & \textbf{+1.73 {\tiny[+0.73, +2.84]}} & +0.26 {\tiny[$-$1.40, +1.87]} \\
\midrule
\multicolumn{5}{l}{\textit{(b) Co-annotated training}} \\
100\% & pooled & .722 & +0.03 {\tiny[$-$0.56, +0.63]} & \textbf{$-$1.18 {\tiny[$-$1.81, $-$0.57]}} \\
100\% & shared adapter & .714 & \textbf{$-$1.11 {\tiny[$-$1.68, $-$0.51]}} & \textbf{$-$1.78 {\tiny[$-$2.53, $-$1.04]}} \\
100\% & shared enc. & .722 & \textbf{$-$0.81 {\tiny[$-$1.31, $-$0.30]}} & \textbf{$-$1.12 {\tiny[$-$1.68, $-$0.53]}} \\
10\% stance & pooled & .657 & $-$0.18 {\tiny[$-$1.60, +0.81]} & $-$0.72 {\tiny[$-$2.14, +0.65]} \\
10\% stance & shared adapter & .667 & +0.77 {\tiny[$-$0.17, +1.71]} & $-$0.13 {\tiny[$-$1.53, +1.24]} \\
\bottomrule
\end{tabular}}
\end{table}

\begin{figure*}[t]
\centering
\includegraphics[width=\textwidth]{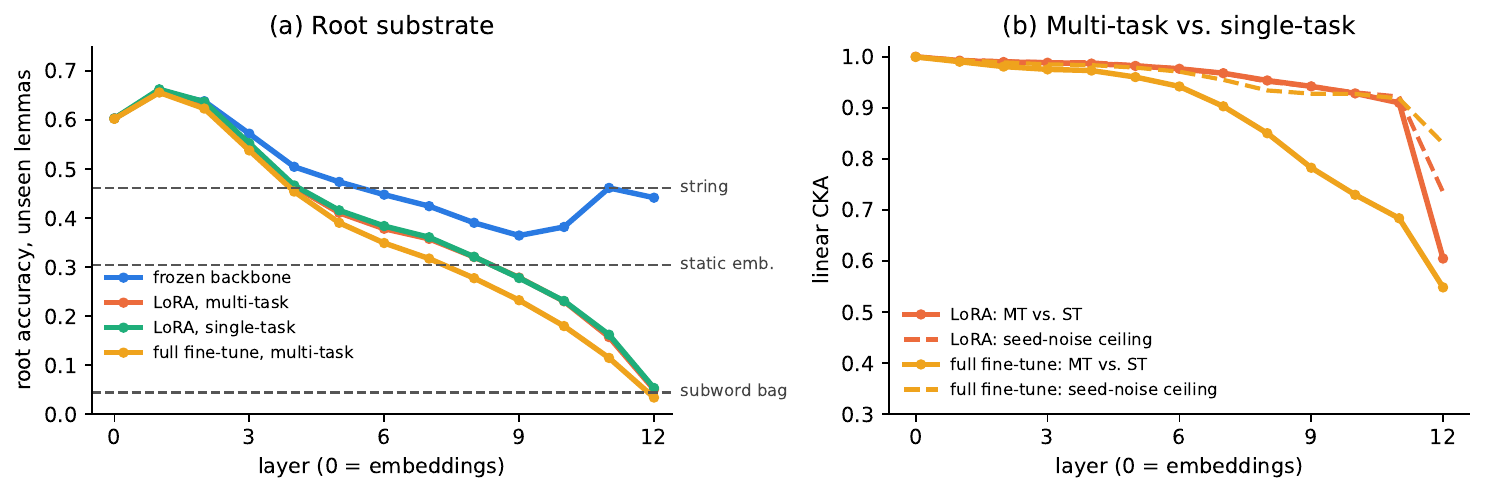}
\caption{(a) Root identification on held-out lemmas by layer (nearest-centroid probe, 400 roots; bands span three seeds), with the character-trigram, static-embedding, and bag-of-subwords baselines.
All conditions share the same lower-layer root representation; adaptation removes root information only in the upper layers. (b) Linear CKA between MT and ST representations of the same task (solid) against the seed-noise ceiling between two MT seeds (dashed).}
\label{fig:redundant}
\end{figure*}

The tasks are related (\autoref{sec:data}), so the near-absence of transfer needs an explanation.
\autoref{tab:predictions} sets out three and what each predicts.

\paragraph{Encoder strength.}
If a strong encoder left nothing for the tasks to share, a weaker encoder should open a gap.
Truncating MAR\-BERT\-v2 to its first 6 or 3 layers lowers the MT test mean from 0.724 to 0.713 and 0.696, but with full data MT$-$ST on test stays within half a point of zero at both levels of sharing, and every interval contains zero (\autoref{tab:mechanisms}a).
A weaker encoder might instead matter only once a task is short of data, so we also truncated it with 10\% of stance data.
The pattern of \autoref{sec:scarce} holds at every depth: the pooled modules give no reliable gain ($-0.76$ to $+0.35$), and the shared adapter gains 1.13, 1.13, and 1.73 points on test at 12, 6, and 3 layers, every interval excluding zero.
The gain does not grow reliably as the encoder weakens, since the 6- and 12-layer gains are equal and the intervals overlap widely.
Development data point the same way only with a truncated encoder: at 6 layers MT is 1.10 points ahead ($[-0.27, +2.48]$), and 1.61 ($[+0.21, +3.03]$) with per-task checkpoint selection (\autoref{sec:controls}), the only scarce-data development interval that excludes zero.
Across the tested encoder depths, shared capacity and data scarcity are more informative about the benefits of joint training than encoder strength.

\paragraph{Label co-occurrence.}
The one per-source gain at full data, Mawqif sentiment with a shared encoder (\autoref{sec:full}), is on tweets that also carry stance and sarcasm labels, which suggests that transfer may need the partner's label on the same text.
Training the co-annotated tweets with all their labels in the same step does not help.
With full data, it leaves MT 1.1--1.8 points behind ST on development data at all three levels of sharing, and 0.8--1.1 points behind on test with shared capacity; at 10\% of stance data, the shared adapter's test gain shrinks from +1.13 to +0.77 (\autoref{tab:mechanisms}b).

\paragraph{Label redundancy.}
An alternative explanation is that each task already learns part of the information provided by its related tasks.
A task's own adapter encodes part of its partner's signal: on the 619 Mawqif test tweets, a linear probe recovers sentiment from the stance adapter at macro-F1 0.611$\pm$0.004, above the frozen encoder (0.582) and below the sentiment adapter itself (0.644$\pm$0.007).
If redundancy is why joint training adds nothing, removing a task's own labels should make its partners' supervision valuable.
It does, but only where that supervision can reach the task's token states: with isolated adapters or pooled modules, the partners' gradients reach the stance model at most through the small modules on the pooled representation, and MT gains nothing, whereas a shared adapter or encoder carries them into the token states (\autoref{sec:scarce}).

Shared capacity has a cost when data are plentiful: the task with the most data captures it.
The rank-24 shared adapter has an effective rank of 7.6, against 12.6 for the three isolated adapters combined, and its update covers 26\% of the sentiment adapter's subspace but only 17\% of stance's and 14\% of sarcasm's (random: 3\%).
This is consistent with the shared adapter's small loss at full data and with its gain once stance data are scarce.

\paragraph{Where adaptation happens.}
The representations show the same redundancy layer by layer.
The root of a held-out lemma is identified with 0.60 accuracy already at the embedding layer (token, position, and segment embeddings summed and normalised) and 0.66 at layer 1, against 0.46 for the character-trigram baseline, 0.30 for the static token embeddings, and 0.04 for a bag-of-subwords probe, with similar accuracy across dialects (Egyptian 0.63, Gulf 0.62, Levantine 0.69, MSA 0.65; \autoref{fig:redundant}a).
This lower-layer representation is the same in every condition: with LoRA or full fine-tuning, single- or multi-task, layer-1 root accuracy stays at 0.65--0.67, and CKA between the frozen and the adapted encoder stays at 0.98 (at least 0.96) in layer 2.

Adaptation predominantly changes the upper layers.
Root information at layer 12 falls from 0.44 in the frozen encoder to 0.05 under LoRA, and switching off one layer's adapter at a time shows that the stance adapters fix 320 more test predictions per 1{,}000 examples than they break over layers 7--12, against 38 over layers 1--6; the sentiment adapters fix 91 against 12, and the sarcasm adapter stays within $\pm$13 (\autoref{app:layerwise}).

Up to layer 11, MT and ST representations of the same task are as similar as two seeds of the same model (\autoref{fig:redundant}b).
That fine-tuning changes mainly the upper layers is known for English BERT \cite{merchant-etal-2020-happens,mosbach-etal-2020-interplay-fine}; what our comparison adds is that multi-task and single-task adaptation change them in the same way, at least up to layer 11.

The tasks differ in how much they need to change: unfreezing the encoder helps stance by 2.2 points for the ST model (ExaASC $+5.7$) and 0.5 for MT, and leaves sarcasm unchanged.

\section{Conclusion}
\label{sec:conclusion}

We systematically varied the degree of capacity sharing and the amount of target-task training data to investigate under which conditions three related Arabic semantic and pragmatic tasks benefit from joint training relative to matched single-task controls.
%
With full training data, joint training yields no statistically reliable performance gains at any tested level of capacity sharing, and with isolated adapters, it degrades performance when stance training data are scarcest.
%
With shared capacity and scarce training data, joint training yields performance gains on the test set (\autoref{sec:scarce}), but these gains are corroborated by the development set results in only one setting and therefore require replication.
%
Repeated experiments also show that two sets of runs using the same five seeds can differ by more than half a point, highlighting the importance of run-to-run variability when interpreting multi-task performance differences of this magnitude.
%
Our experiments provide little support for encoder strength or label co-occurrence as explanations for the limited transfer observed. Single-task and multi-task models adapt the same upper layers in similar ways, suggesting that each task already learns part of the information that could otherwise be gained from joint training.
%
For related tasks using a strong pretrained encoder, these findings suggest a simple default strategy: 
%
train isolated task-specific adapters when sufficient training data are available for each task, consider sharing capacity when a target task has limited training data, and explore cross-task information through inputs derived from models trained on additional data, an approach shown to benefit Arabic stance detection \cite{verma-etal-2026-ttlab}.

\section*{Limitations}
\label{sec:limitations}
Only stance is made scarce, the shared encoder is tested at 10\% of stance data only, and the gains under scarcity are significant on test but, except with a 6-layer encoder and per-task checkpoint selection, not on development data; the 10\% shared-encoder interval only just excludes zero.
The 5\% cells and the pooled 25\% cell use one run per seed and were not re-checked under the protocol controls, and the pooled 25\% cell has four seeds.

The results are shown for three tasks on one encoder family, and we weaken the encoder only by truncation, which also removes the upper layers in which task adaptation happens; tasks with less correlated labels, or encoders weakened in other ways, may behave differently.

The benchmark comparison uses three seeds and the MT--ST comparisons five; the five-seed pooled model averages 0.724 on test against 0.727 for the three-seed mean.
Dialect labels for most of the data are model-predicted rather than gold. These predictions were not independently validated in our experimental setting, which limits the reliability of the per-dialect analysis, particularly for the smallest cells.
Roots are assigned by an MSA morphological analyser, so the root analysis covers root-bearing words in dialectal tweets but not purely dialectal morphology.
The cross-task probe uses 619 tweets, so differences below about 0.02 are within noise.
The screens in block (d) of \autoref{tab:ablations} use a single seed, and an early hyperparameter sweep was run on test data and an earlier Mawqif split, so we report only its decision (warm-up ratio 0.03, re-checked on development data).
We compare against one open LLM (Gemma~4, 8B, 4-bit) with simple prompts; larger or Arabic-specific LLMs, or better prompts, may do better.

\section*{Ethical Considerations}

\paragraph{Data and licensing.}
All seven datasets are publicly available research corpora used in accordance with their licenses and terms of use (\autoref{tab:datasets}).
Twitter-derived datasets are used as distributed by their creators; we do not redistribute tweet text and will release identifiers, splits, predictions, and code, subject to the respective dataset licenses and terms of use.
We did not collect new data or recruit annotators.

\paragraph{Privacy.}
Social-media posts may contain personal information about their authors or others.
We use the data only in aggregate for model training and evaluation, perform no user-level analysis, and report no individual examples that could identify authors.

\paragraph{Dialect labels and fairness.}
Dialect labels for most data are predicted by an automatic classifier and may misattribute text from under-represented varieties.
Performance varies substantially across dialects (\autoref{tab:main-results}), and Gulf and MSA dominate the training data.
Deployments should not assume uniform quality across Arabic-speaking communities.

\paragraph{Potential misuse.}
Stance and sarcasm classifiers applied to political or social targets could be misused to profile or monitor individuals' opinions.
Our models are intended for aggregate research on Arabic online discourse, not for decisions about individuals.
Because errors are concentrated in subjective and sarcastic content, outputs should not be treated as reliable judgments of any single author's intent.

\paragraph{Use of AI assistants.}
A large language model (Claude) was used only to polish the wording of individual sentences; all ideas, experiments, analyses, and conclusions are the authors' own.

\bibliography{custom}

\appendix

\section{Test Bed}
\label{app:testbed}

\begin{figure}[t]
\centering
\begin{tikzpicture}[
  font=\footnotesize,
  node distance=4mm,
  box/.style={draw, rounded corners=1.5pt, align=center, minimum height=7mm, inner sep=2.5pt},
  frozen/.style={box, fill=gray!10, draw=gray!60},
  trained/.style={box, fill=blue!7, draw=blue!55},
  lora/.style={box, dashed, fill=orange!10, draw=orange!70, text=orange!70!black, font=\scriptsize},
  head/.style={box, fill=green!8, draw=green!50!black, minimum width=19mm},
  inp/.style={box, fill=black!4, draw=black!30},
  arr/.style={-{Latex[length=1.6mm]}, semithick},
]
\node[inp, minimum width=30mm] (x) {Input tokens $x$};
\node[inp, fill=purple!5, draw=purple!45, right=5mm of x] (m) {Surface morph.\ cues\\[-1pt]\scriptsize affixes, diacritics, markers};
\node[frozen, above=of x, minimum width=34mm] (enc) {MAR\-BERT\-v2 \scriptsize(frozen)};
\node[lora, left=3mm of enc] (lora) {LoRA$_{t}$\\[-1pt] on $Q,V$};
\draw[orange!70, dashed, semithick] (lora) -- (enc);
\node[trained, above=of enc, minimum width=34mm] (pool) {Masked mean pool};
\node[trained, above=4mm of pool, minimum width=34mm] (piv) {MSA pivot\\[-1pt]\scriptsize anchor attention, grounded to $h_p$};
\node[trained, above=6mm of piv, minimum width=34mm] (fuse)
  {Gated morph.\ fusion\\[-1pt] \scriptsize $h = \mathrm{LN}\big(g\,h_{a} + (1-g)\,h_{m}\big)$};
\node[head, above=5mm of fuse] (sen) {Sentiment};
\node[head, left=2mm of sen] (sar) {Sarcasm};
\node[head, right=2mm of sen] (sta) {Stance};
\node[box, fill=red!6, draw=red!50, above=4mm of sen, minimum width=61mm] (loss)
  {Uncertainty-weighted loss:\;
   $\sum_{t} \frac{\mathcal{L}_{t}}{\sigma_{t}^{2}} + \tfrac{1}{2}\log\sigma_{t}^{2}$};
\draw[arr] (x) -- (enc);
\draw[arr] (enc) -- node[right, font=\scriptsize] {$H$} (pool);
\draw[arr] (pool) -- node[right, font=\scriptsize] {$h_{p}$} (piv);
\draw[arr] (piv) -- node[right, font=\scriptsize] {$h_{a}$} (fuse);
\draw[arr, purple!70!black] (m.north) |- node[pos=0.25, right, font=\scriptsize] {$h_{m}$} (fuse.east);
\foreach \h in {sar, sen, sta} {
  \draw[arr] (fuse.north) -- (\h.south);
  \draw[arr] (\h) -- (\h |- loss.south);
}
\end{tikzpicture}
\caption{The test bed (pooled level of sharing). A frozen MARBERTv2 encoder with task-specific LoRA adapters ($Q,V$) produces token states that are mean-pooled to $h_p$, which pass through an MSA pivot (one transformer layer over four learned anchor vectors, gated back toward $h_p$) to give $h_a$; a learned scalar gate $g = \sigma(\mathrm{MLP}([h_a; h_m]))$ mixes $h_a$ with 32 projected surface morphological features $h_m$. Three two-layer MLP heads are trained with an uncertainty-weighted loss; $\mathcal{L}_t$ is the per-source weighted cross-entropy ($w_s \propto 1/\sqrt{n_s}$).}
\label{fig:architecture}
\end{figure}
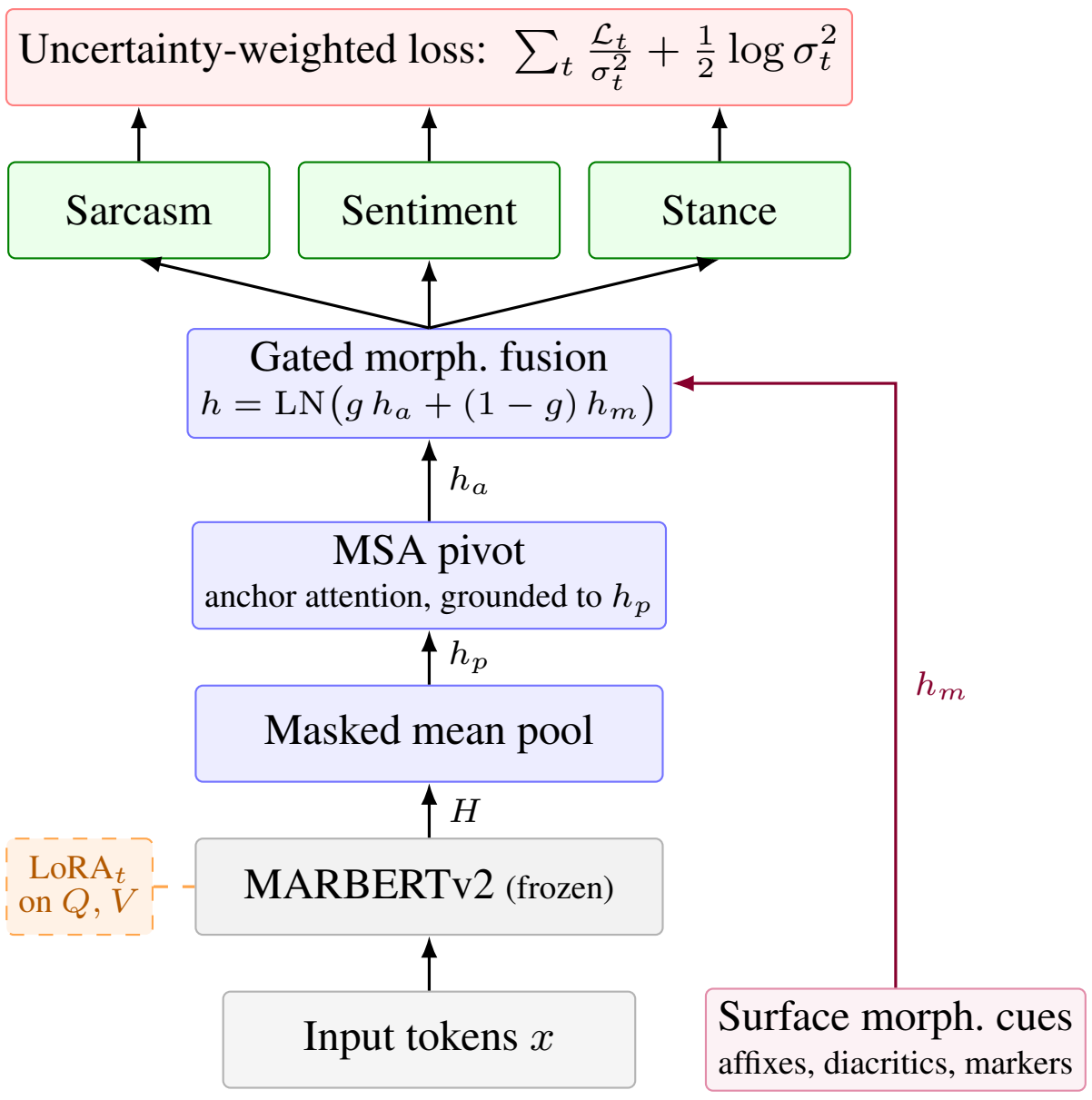

\autoref{fig:architecture} shows the test bed at the pooled level of sharing.
For task $t$, attention layer $\ell$, and projection $p\in\{Q,V\}$, the adapted transformation is
$\mathbf{y}_{\ell,p}^{(t)} = W_{\ell,p}\mathbf{x}+\mathbf{b}_{\ell,p} + \frac{\alpha}{r} B_{\ell,p}^{(t)}A_{\ell,p}^{(t)}\mathbf{x}$,
where $W_{\ell,p}$ and $\mathbf{b}_{\ell,p}$ are frozen pretrained parameters and $A_{\ell,p}^{(t)}\in\mathbb{R}^{r\times d}$, $B_{\ell,p}^{(t)}\in\mathbb{R}^{d\times r}$ are trainable, with $r=8$, $\alpha=16$, and $B$ initialised to zero.
Batches are single-task, so the active task selects its adapter pair, and the other adapters receive no gradient.
The task of each batch is drawn with probability proportional to $n_t^{0.5}$, where $n_t$ is the number of training examples of task $t$, and its examples are drawn uniformly from the task's merged sources.
The three adapter sets together hold 885k parameters (295k per task); with the downstream stack and heads, the model trains 12.7M of its 176M parameters (7.3\%).
The MSA pivot applies one transformer layer to four learned anchor vectors together with $h_p$ and mixes the result back toward $h_p$ with a learned gate, and the morphological fusion gates in 32 hand-engineered surface features per tweet (affix and clitic rates, diacritisation density, and dialect- and register-indicative markers); three two-layer MLP heads read the fused 768-dimensional representation.
Each task $t$ carries a learned log-variance $\log\sigma_t^2$ and enters the loss as $\mathcal{L}_t/\sigma_t^2 + \tfrac{1}{2}\log\sigma_t^2$ \cite{kendall2018cvpr}; within a task, examples are weighted by $1/\sqrt{n_s}$ for source size $n_s$, normalised to mean 1.0.
Training uses AdamW (learning rate $2\times10^{-4}$, dropout 0.25, weight decay 0.01, batch size 128) for 20{,}000 steps with a one-cycle schedule (linear warm-up over the first 3\% of steps, then linear decay); when two variants tie on development data within seed variation, we keep the one with fewer trainable components.

\section{Benchmark Comparison}
\label{app:benchmarks}

\begin{table}[t]
\centering
\small
\caption{The test bed (pooled, three seeds, mean $\pm$ std) vs.\ published baselines on the seven benchmark rows it can be compared on. Each row uses the cited work's metric; positive $\Delta$ (points) is an improvement. Mawqif stance is reported on both the dataset paper's macro-F1 and the StanceEval2024 F$_{\text{avg2}}$ (favor/against), whose shared-task baseline is 0.781 \citep{anlprg2024stanceeval}.}
\label{tab:sota}
\resizebox{1.0\columnwidth}{!}{%
\begin{tabular}{lp{1.5cm}p{3.0cm}lr}
\toprule
Task & Dataset & Prior result & Ours & $\Delta$ \\
\midrule
Sarcasm   & i\-Sar\-casm\-E\-val (Arabic) & CS-UM6P (best team, Subtask A) 0.563 (F1-sarc.) \cite{farha2022isarcasmeval} & \textbf{0.623{\tiny$\pm$0.007}} & \textbf{+6.03} \\
Sarcasm   & Mawqif & AraBERT-twitter 0.595 (macro-F1) \cite{anlprg2024stanceeval} & \textbf{0.682{\tiny$\pm$0.026}} & \textbf{+8.65} \\
Sentiment & Mawqif & AraBERT-twitter 0.646 (macro-F1) \cite{anlprg2024stanceeval} & \textbf{0.706{\tiny$\pm$0.012}} & \textbf{+6.03} \\
Stance    & Mawqif & AraBERT-twitter 0.619 (macro-F1, F$_{\text{avg3}}$) \cite{alturayeif2022mawqif} & \textbf{0.673{\tiny$\pm$0.020}} & \textbf{+5.44} \\
Stance & Mawqif & AlexUNLP (best StanceEval2024 system) 0.844 (F$_{\text{avg2}}$) \cite{badran-etal-2024-alexunlp} & 0.814{\tiny$\pm$0.012} & $-$3.00 \\
Sarcasm   & ArSarcasm-v2 & BhamNLP (rank 1 of 27) 0.623 (F1-sarc.) \cite{farha2021wanlp} & 0.562{\tiny$\pm$0.013} & $-6.09$ \\
Sentiment & ArSarcasm-v2 & SAIDS 0.760 (F1-PN) \cite{kaseb-farouk-2022-saids} & 0.724{\tiny$\pm$0.006} & $-3.60$ \\
\bottomrule
\end{tabular}}
\end{table}

The test bed wins 4 of the 7 comparable rows (\autoref{tab:sota}); on Mawqif stance it beats the dataset paper's baseline on macro-F1 but trails the best StanceEval2024 system, an ensemble with contrastive losses, on F$_{\text{avg2}}$.
The single-task control also beats all four baselines (0.604 on iSarcasmEval, 0.661 on Mawqif sarcasm, 0.690 on Mawqif sentiment, and 0.680 on Mawqif stance), so the wins come from the recipe, not from joint training.
Both losses on ArSarcasm-v2 concern a dataset whose sarcasm labels were added by re-annotating sentiment corpora and are subjective and annotator-dependent \cite{abufarha2020arsarcasm}, and whose test set is far more sarcastic than its training split (\autoref{app:prior}).

\begin{table}[h]
\centering
\small
\caption{Matched single-dataset specialists for the two benchmark rows whose baselines are dataset-native: AraBERT-large-twitter fully fine-tuned on that dataset alone, following the baseline's filter, split, and metric. These rows measure pretrained-representation gains and are not attributed to the test bed.}
\label{tab:specialists}
\resizebox{\columnwidth}{!}{%
\begin{tabular}{llp{3.0cm}lr}
\toprule
Task & Dataset & Prior result & Specialist & $\Delta$ \\
\midrule
Sentiment & ArSAS & Mazajak (CNN-LSTM) 0.900 (F1-PN) \cite{farha2019mazajak} & 0.931 (1 seed) & +3.14 \\
Sentiment & Arabic 100k Reviews & LR + FastText 0.909 (Accuracy, pos/neg) \cite{elbasiony2024xai} & 0.918{\tiny$\pm$0.000} & +0.86 \\
\bottomrule
\end{tabular}}
\end{table}

For two further rows whose baselines are dataset-native, we report matched specialists that fully fine-tune AraBERT-large-twitter \cite{antoun-etal-2020-arabert} on one dataset (learning rate $10^{-5}$, batch size 16, 10k steps, best development macro-F1), following each baseline's own filter and split (\autoref{tab:specialists}).

\section{LLM Baseline}
\label{app:llm}

We query Gemma~4 (\texttt{gemma4:latest}, 8B parameters, 4-bit quantised, served by Ollama) through an OpenAI-compatible endpoint with temperature 0, at most 8 output tokens, and thinking disabled, on the full test set of every source.
The system prompt reads \enquote{You are an expert annotator of Arabic social-media text, fluent in Modern Standard Arabic and all Arabic dialects.}
The user prompt asks the task question in English (sarcasm: \enquote{Is the following Arabic text sarcastic? Sarcasm says the opposite of what is meant, usually to mock or criticise.}; sentiment: \enquote{What is the overall sentiment of the following Arabic text?}; stance: \enquote{What is the author's stance towards the target \textit{T} in the following Arabic text?}, with a one-line definition of each label), lists the labels of the source, asks for the label only, and appends the tweet.
In the few-shot setting, three training examples per class from the same source, fixed across test items, precede the test item as user--assistant turns.
Answers are matched to the label set; all but four of 26{,}969 zero-shot answers and all few-shot answers were valid labels, and invalid answers count as the source's majority label.
Three examples help sarcasm (0.386 $\to$ 0.626) and sentiment (0.540 $\to$ 0.630) but not stance (0.666 $\to$ 0.624); on Mawqif stance, zero-shot Gemma~4 comes within one point of the test bed on F$_{\text{avg2}}$ (\autoref{tab:llm}).

\begin{table}[h]
\centering
\footnotesize
\caption{Gemma~4 vs.\ the test bed (test macro-F1 aggregated over each task's sources; test bed: pooled, three-seed mean).}
\label{tab:llm}
\begin{tabular}{lccc}
\toprule
& Zero-shot & 3-shot & Test bed \\
\midrule
Sarcasm & .386 & .626 & .728 \\
Sentiment & .540 & .630 & .730 \\
Stance & .666 & .624 & .723 \\
Mean & .531 & .627 & .727 \\
\midrule
Mawqif stance F$_{\text{avg2}}$ & .806 & .789 & .814 \\
\bottomrule
\end{tabular}
\end{table}

\section{Results by Dialect}
\label{app:dialects}

\begin{table}[t]
\centering
\small
\caption{Test macro-F1 of the test bed by dialect (seed 42; $n$ in parentheses). Overall: three-seed mean $\pm$ sample std. Bootstrap 95\% intervals (1,000 resamples) range from $\pm$0.009 (MSA sentiment) to $\pm$0.100 (Maghrebi sarcasm).}
\label{tab:main-results}
\resizebox{\columnwidth}{!}{%
\begin{tabular}{lccc}
\toprule
Dialect & Sarcasm & Sentiment & Stance \\
\midrule
MSA        & 0.710 (3122) & 0.736 (9702) & 0.784 (1478) \\
Egyptian   & 0.740 (853)  & 0.673 (1852) & 0.534 (350)  \\
Levantine  & 0.681 (246)  & 0.780 (996)  & 0.756 (427)  \\
Gulf       & 0.694 (726)  & 0.734 (2291) & 0.713 (3935) \\
Maghrebi   & 0.769 (72)   & 0.707 (770)  & 0.676 (149)  \\
\midrule
Overall (3-seed) & \textbf{0.728} $\pm$ 0.005 & \textbf{0.730} $\pm$ 0.001 & \textbf{0.723} $\pm$ 0.003 \\
\bottomrule
\end{tabular}}
\end{table}

\begin{table}[h]
\centering
\footnotesize
\setlength{\tabcolsep}{2pt}
\caption{MT$-$ST test macro-F1 (points) of the pooled model by dialect and task (five seeds; 95\% bootstrap interval over seeds and examples; number of test examples in parentheses). Dialect labels are partly model-predicted (\autoref{sec:data}). No interval excludes zero.}
\label{tab:dialect-mtst}
\resizebox{\columnwidth}{!}{%
\begin{tabular}{lccc}
\toprule
Dialect & Sarcasm & Sentiment & Stance \\
\midrule
Egyptian & +0.40 {\tiny[$-$1.84, +2.80]} {\tiny(853)} & +0.17 {\tiny[$-$0.85, +1.24]} {\tiny(1852)} & +0.07 {\tiny[$-$3.39, +3.53]} {\tiny(350)} \\
Gulf & +1.64 {\tiny[$-$1.96, +5.01]} {\tiny(726)} & +0.18 {\tiny[$-$0.75, +1.15]} {\tiny(2291)} & +0.29 {\tiny[$-$1.24, +1.53]} {\tiny(3935)} \\
Levantine & $-$0.78 {\tiny[$-$4.15, +2.68]} {\tiny(246)} & +1.03 {\tiny[$-$0.17, +2.22]} {\tiny(996)} & $-$0.35 {\tiny[$-$3.53, +2.55]} {\tiny(427)} \\
Maghrebi & +2.30 {\tiny[$-$2.80, +8.44]} {\tiny(72)} & $-$0.88 {\tiny[$-$2.73, +0.81]} {\tiny(770)} & $-$1.86 {\tiny[$-$6.40, +3.43]} {\tiny(149)} \\
MSA & +0.60 {\tiny[$-$0.47, +1.76]} {\tiny(3122)} & $-$0.11 {\tiny[$-$0.54, +0.38]} {\tiny(9702)} & +0.20 {\tiny[$-$1.19, +1.55]} {\tiny(1478)} \\
\bottomrule
\end{tabular}}
\end{table}

\autoref{tab:main-results} breaks the test bed's results down by dialect.
For the smallest subsets, sampling error dominates seed variation: Maghrebi sarcasm has only 72 test items, so its bootstrap interval ($\pm$0.100) is about twenty times the seed standard deviation of overall sarcasm.
MSA makes up 62\% of the sarcasm and sentiment test sets and scores within two points of the task aggregates.
Stance is Gulf-dominant (62\% of its test set, from ArabicStanceX and ExaASC), and Gulf stance (0.713) is close to the aggregate (0.723).
Egyptian stance (0.534, $n=350$) falls 14.2 points below the next lowest dialect; its label and length distributions and dialect-identifier confusion do not differ noticeably from the other stance dialects, so the gap remains unexplained.
\autoref{tab:dialect-mtst} gives MT$-$ST per dialect: no interval excludes zero, and the largest differences are on the smallest subsets (Maghrebi sarcasm, 72 tweets; Maghrebi stance, 149), where the intervals span 10--11 points.

\section{Ablation Path}
\label{app:ablations}

\begin{table*}[t]
\centering
\small
\caption{Ablation path to the test bed (test macro-F1; Dev: mean development macro-F1, used for all decisions). Blocks (a)--(c): 3-seed mean $\pm$ sample std (seeds 42/43/44, 20k steps); each block starts from the model of the previous block, and each further row changes one component of its block's first row. (a) Reference with a linear sluice mixer and a shared BiLSTM. (b) Mixer removed. (c) BiLSTM also removed: the test bed (bold). Shared LoRA (r=24) has the same parameter count as three task adapters of rank 8. (d) Single-seed screens on the test bed (seed 42, 10k steps) against a matched 10k reference. $^{*}$Seed 42 only.}
\label{tab:ablations}
\begin{tabular}{lccccc}
\toprule
Variant & Sarcasm & Sentiment & Stance & Mean & Dev \\
\midrule
\multicolumn{6}{l}{\textit{(a) Reference: sluice mixer, shared BiLSTM}} \\
Base (MT) & .717{\tiny$\pm$.005} & .725{\tiny$\pm$.002} & .708{\tiny$\pm$.005} & .716{\tiny$\pm$.002} & .773$^{*}$ \\
Shared LoRA (r=24) & .720{\tiny$\pm$.006} & .725{\tiny$\pm$.003} & .695{\tiny$\pm$.004} & .713{\tiny$\pm$.003} & .767 \\
$\rightarrow$ Graph mixer & .724{\tiny$\pm$.006} & .729{\tiny$\pm$.005} & .702{\tiny$\pm$.009} & .718{\tiny$\pm$.004} & .770 \\
\midrule
\multicolumn{6}{l}{\textit{(b) No mixer, shared BiLSTM}} \\
$-$ Mixer (MT) & .729{\tiny$\pm$.009} & .728{\tiny$\pm$.002} & .709{\tiny$\pm$.010} & .722{\tiny$\pm$.000} & .773 \\
Single-task control & .728{\tiny$\pm$.007} & .729{\tiny$\pm$.003} & .704{\tiny$\pm$.006} & .721{\tiny$\pm$.002} & .771 \\
Masked BiLSTM & .725{\tiny$\pm$.012} & .729{\tiny$\pm$.001} & .704{\tiny$\pm$.010} & .719{\tiny$\pm$.001} & .774 \\
\midrule
\multicolumn{6}{l}{\textit{(c) No mixer, no BiLSTM (task-isolated)}} \\
\textbf{$-$ BiLSTM (MT, test bed)} & \textbf{.728{\tiny$\pm$.005}} & \textbf{.730{\tiny$\pm$.001}} & \textbf{.723{\tiny$\pm$.003}} & \textbf{.727{\tiny$\pm$.002}} & .773 \\
Single-task control & .720{\tiny$\pm$.003} & .728{\tiny$\pm$.002} & .714{\tiny$\pm$.004} & .720{\tiny$\pm$.002} & .778 \\
$-$ MSA pivot $-$ morph.\ fusion & .727{\tiny$\pm$.009} & .730{\tiny$\pm$.000} & .719{\tiny$\pm$.009} & .725{\tiny$\pm$.002} & .771 \\
$+$ Stem/root views & .731{\tiny$\pm$.008} & .724{\tiny$\pm$.004} & .703{\tiny$\pm$.008} & .720{\tiny$\pm$.002} & .771 \\
\midrule
\multicolumn{6}{l}{\textit{(d) Single-seed screens on the test bed}} \\
10k reference & .731 & .730 & .715 & .725 & .770 \\
$+$ character-level BiLSTM before tokenization & .727 & .726 & .715 & .723 & .775 \\
Trainable encoder & .722 & .732 & .735 & .730 & .775 \\
LoRA on $Q,K,V$ & .723 & .730 & .729 & .728 & .773 \\
LoRA on all linear layers & .719 & .729 & .727 & .725 & .773 \\
Uniform task weighting & .723 & .728 & .725 & .725 & .764 \\
SaudiBERT encoder & .720 & .721 & .699 & .713 & .762 \\
CAMeLBERT-DA encoder & .704 & .696 & .687 & .696 & .742 \\
AraBERT-large-twitter encoder & .707 & .733 & .736 & .725 & .775 \\
\bottomrule
\end{tabular}
\end{table*}

\autoref{tab:ablations} follows the path from a reference with a sluice mixer and a shared BiLSTM to the task-isolated test bed.
No trainable module shared across tasks helps: each of the four (a linear sluice mixer, a graph-attention mixer, a capacity-matched shared adapter, and a BiLSTM over the adapted token states) lowers the test mean, by 0.55, 0.36, 0.31, and 0.5 points, and none improves the development mean.
The BiLSTM is the one case where development and test data disagree: on development data the variants with and without it tie (0.773--0.774), so we remove it on grounds of parsimony, not accuracy.
The modules on the pooled representation are cheap and slightly useful: removing both the MSA pivot and the morphological fusion cuts trainable parameters from 12.7M to 2.7M and lowers the mean by 0.2 points on both development and test data, so we keep them.
Adding stem and root views, which help single-task dialectal sentiment \cite{abusaleh-etal-2026-ttlab}, lowers stance by 2.0 points.

Apart from the two weaker encoders, the single-seed screens in block (d) are within 0.6 points of their reference on test and on development data; the trainable encoder, the character BiLSTM, and AraBERT-large-twitter are 0.5 points ahead on development data.
At 20k steps over several seeds, this advantage disappears for the trainable encoder (\autoref{tab:sharing}, shared encoder) and the character BiLSTM (0.770 vs.\ 0.773, three seeds), but not for AraBERT-large-twitter (0.780 vs.\ 0.773, three seeds; \autoref{app:backbone}).
The training-recipe variants we also tried (source-specific adapters, data rebalancing, and task cascades) did not improve on their reference (\autoref{app:variants}).

\section{Backbone Selection}
\label{app:backbone}

\begin{table}[h]
\centering
\small
\caption{Frozen-backbone comparison (test macro-F1), run with an earlier version of the downstream architecture and an earlier Mawqif split; only the ranking is used.}
\label{tab:encoder}
\begin{tabular}{lcccc}
\toprule
Backbone & Sarc. & Sent. & Stance & Mean \\
\midrule
MARBERTv2 (used) & \textbf{0.711} & 0.703 & \textbf{0.852} & \textbf{0.755} \\
SaudiBERT & 0.700 & \textbf{0.706} & 0.830 & 0.746 \\
CAMeLBERT-DA & 0.698 & 0.667 & 0.799 & 0.721 \\
AraBERTv2 & 0.647 & 0.652 & 0.788 & 0.696 \\
\bottomrule
\end{tabular}
\end{table}

We compared four Arabic encoders with frozen parameters and fixed training settings (\autoref{tab:encoder}).
This comparison used an earlier downstream architecture (dialect-conditioned blocks instead of task-specific LoRA) and an earlier Mawqif split, and was read on test data, so its scores are not comparable to the main results; we therefore re-checked the choice on development data.
On the final architecture (single seed, 10k steps; \autoref{tab:ablations}, block d), SaudiBERT trails MARBERTv2 by 1.2 points and CAMeLBERT-DA by 2.9 in mean macro-F1, while AraBERT-large-twitter ties it on test (0.725).
With the full 20k steps and three seeds, AraBERT-large-twitter is ahead of MARBERTv2 on development data (mean 0.780 vs.\ 0.773; +1.5 points on stance, +0.6 on sentiment, a tie on sarcasm) and on test by 0.3 points (0.730 vs.\ 0.727), gaining 2.4 points on stance, losing 1.5 on sarcasm, and tying on sentiment.
It would therefore have been the better choice on development data; we keep MARBERTv2 because all comparisons in this paper are made within one encoder and AraBERT-large-twitter, with about twice the parameters, doubles the cost of every run.
The warm-up ratio, the other choice first made on test data, does not matter: 0.06 and 0.10 reach the same mean development macro-F1 as 0.03 (0.773, three seeds).

\section{Training Variants Not Adopted}
\label{app:variants}

\begin{table}[h]
\centering
\footnotesize
\setlength{\tabcolsep}{3pt}
\caption{Training variants against the legacy sluice-mixer reference (test macro-F1; 3-seed reference 0.716). Seeds per variant in parentheses. Run on an earlier Mawqif split; the exchange gate and the cascades predate task-specific LoRA.}
\label{tab:variants}
\resizebox{\columnwidth}{!}{%
\begin{tabular}{lcccc}
\toprule
Variant & Sarc. & Sent. & Stance & Mean \\
\midrule
Source-isolated LoRA (1) & .707 & .736 & .709 & .717 \\
Private source adapters (1) & .709 & .734 & .695 & .713 \\
Temperature sampling, $T{=}0.3$ (seed 42) & .705 & .722 & .706 & .711 \\
Temperature sampling, $T{=}0.3$ (seed 43) & .715 & .724 & .706 & .715 \\
Source/register exchange gate (1) & .709 & .716 & .704 & .709 \\
Task cascade, joint gradient (1) & .691 & .707 & .690 & .696 \\
Task cascade, stop-gradient (1) & .705 & .703 & .695 & .701 \\
Per-(source, class) weighting (3) & .725 & .728 & .706 & .720 \\
Sentiment LoRA rank 32 (1) & .732 & .730 & .707 & .723 \\
\bottomrule
\end{tabular}}
\end{table}

We adopt a variant only if it improves mean macro-F1 over its reference on at least two seeds without a single-source collapse at the same seed; none of the variants in \autoref{tab:variants} met both criteria.
Source-isolated LoRA lowered iSarcasmEval sarcasm macro-F1 from 0.773 to 0.643, indicating lost cross-source transfer within a task.
Per-(source, class) weighting collapsed Mawqif stance at one seed (F$_{\text{avg2}}$ 0.596 at seed 43).

\section{Label-Prior Shift in ArSarcasm-v2}
\label{app:prior}
The official ArSarcasm-v2 test set is far more sarcastic than its training split (27.4\% vs.\ 17.4\%), and the shift is concentrated in MSA (26\% vs.\ 11\%) and Egyptian (51\% vs.\ 35\%) tweets.
A model trained on the training distribution therefore under-predicts sarcasm on the test set, which the sarcastic-class F1 penalises directly; the same effect explains the large dev-to-test drops reported by shared-task participants \cite{farha2021wanlp}.
Re-estimating the test prior from the model's own posteriors on the unlabelled test tweets with the EM procedure of \citet{saerens2002adjusting}, using no test labels, raises F1-sarcastic from 0.562 to 0.605 (3-seed mean), and to 0.611 with a per-dialect prior, still below the 0.623 baseline.
Even the best threshold chosen on the test labels reaches only 0.616, so the remaining gap reflects the model's ranking of sarcastic tweets rather than its decision threshold.
Re-weighting sarcastic training tweets and down-sampling non-sarcastic MSA tweets moves the threshold in the same way (0.586) without improving the ranking, and costs 3.8 points on iSarcasmEval; we therefore report the plain argmax model.
We recommend that future work on ArSarcasm-v2 report prior-corrected scores alongside the official metric.

\section{Per-Layer Adapter Ablation}
\label{app:layerwise}

\begin{figure}[t]
\centering
\includegraphics[width=\columnwidth]{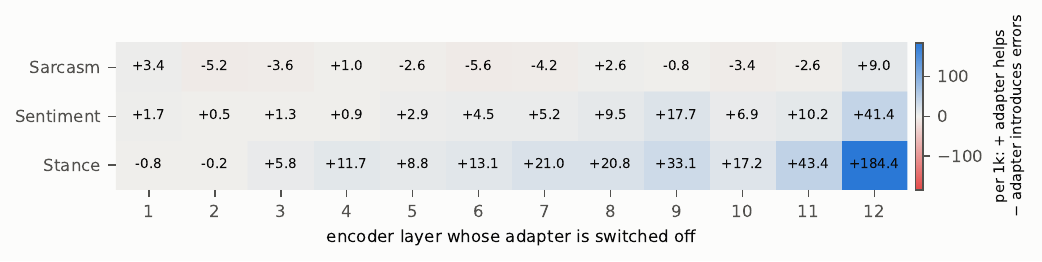}
\caption{Effect of switching off the task adapter at one encoder layer at a time (pooled model, seed 42). Cells give test predictions broken minus fixed per 1,000 examples when that layer's adapter is removed; positive values mean the adapter at that layer helps.}
\label{fig:layerwise}
\end{figure}

\autoref{fig:layerwise} shows the per-layer ablation behind \autoref{sec:why}.
Stance adapters have their largest effect in layers 7--12, peaking at the top layer (+184 per 1{,}000 examples), whose states feed the pooling directly.
Sentiment adapters act in the same layers, and the sarcasm adapter is close to neutral throughout.

\end{document}